\documentclass[letterpaper]{article}
\usepackage[preprint]{aaai2027}
\usepackage[hyphens]{url}
\usepackage{graphicx}
\usepackage{natbib}
\usepackage{caption}
\usepackage{amsmath}
\usepackage{amssymb}
\usepackage{booktabs}
\usepackage{array}
\usepackage{multirow}

\title{ACGaussian: Atlas-Compressed Object Semantics for 3D Gaussian Splatting}
\author{
    Xu Wang\textsuperscript{\rm 1},
    Haojie Chen\textsuperscript{\rm 1},
    Lingzhuo Liu\textsuperscript{\rm 1},
    Qiudan Zhang\textsuperscript{\rm 1}\corresponding,
    Yun Zhang\textsuperscript{\rm 2}
}
\affiliations{
    \textsuperscript{\rm 1}Guangdong Provincial Key Laboratory of Visual Media and Multidimensional Intelligence, CSSE, Shenzhen University\\
    \textsuperscript{\rm 2}School of Electronics and Communication Engineering, Sun Yat-sen University\\
    wangxu@szu.edu.cn, 2510103007@mails.szu.edu.cn, karrie019@qq.com,\\
    qiudanzhang@szu.edu.cn, zhangyun2@mail.sysu.edu.cn
}

\begin{document}

\maketitle

\begin{abstract}
Semantic 3D Gaussian Splatting (3DGS) attaches high-dimensional features to Gaussian primitives but also brings critical challenges such as excessive storage overhead and limited transmission bandwidth. Existing compact-field methods typically redesign field construction, whereas generic vector codecs ignore the 3D structure shared by feature rows. In this paper, we develop ACGaussian, a post-hoc codec that reconstructs a semantic vector for every original Gaussian while leaving the geometry and downstream rendering interface unchanged. Concretely, we design a regional sharing strategy that exploits training-view mask proposals and alpha contributions to identify 3D shared regions. Concurrently, an independent pointwise autoencoder is employed to project source features into a low-dimensional latent space. Afterwards, we develop a semantic- and render-aware rate-distortion optimization to construct a structured dictionary comprising shared bases, assignment indices, and residual codewords for efficient compression. Unlike conventional generic vector codecs, our sharing strategy is constrained by both 3D adjacency and mask proposal support, thereby ensuring semantic consistency. Experiments on 3D-OVS show that our method reduces a lifted 3DGS carrier from 625.9 to 0.8 MB while retaining an mIoU of 86.2, compared with 86.7 for the source field.

\end{abstract}

\begin{center}
\textit{Accepted at AAAI 2027.}\\
\textbf{Code} --- \pdfstartlink attr{/Border [0 0 0]} user{/Subtype /Link /A << /S /URI /URI (https://github.com/CCSunrain/ACGaussian) >>}\url{https://github.com/CCSunrain/ACGaussian}\pdfendlink
\end{center}

\section{Introduction}
3D Gaussian Splatting (3DGS) renders scenes via explicit anisotropic primitives and visibility-aware splatting~\cite{kerbl2023gaussian}. Semantic extensions further attach language or foundation-model-derived features to these primitives, yielding queryable 3D feature fields~\cite{kerr2023lerf,zhou2024feature3dgs,qin2024langsplat,guo2026semanticgaussians}. Such paradigms support a wide range of downstream tasks including segmentation, text localization, promptable selection and editing, at the cost of appending a persistent feature vector to every deployed Gaussian primitive.

To characterize this storage component, we define \emph{semantic carrier} as the deployed per-Gaussian feature tensor, paired with any semantic decoder required for its downstream utilization. This carrier can easily dominate the total storage budget: hundreds of thousands of Gaussians with 512-dimensional features require hundreds of megabytes, even when the underlying geometry is already highly compact. Training images, 2D teacher caches and optimizer states can all be discarded after training, but the source-indexed semantic asset must be retained for normal operation.

\begin{figure}[t]
\centering
\includegraphics[width=1\linewidth]{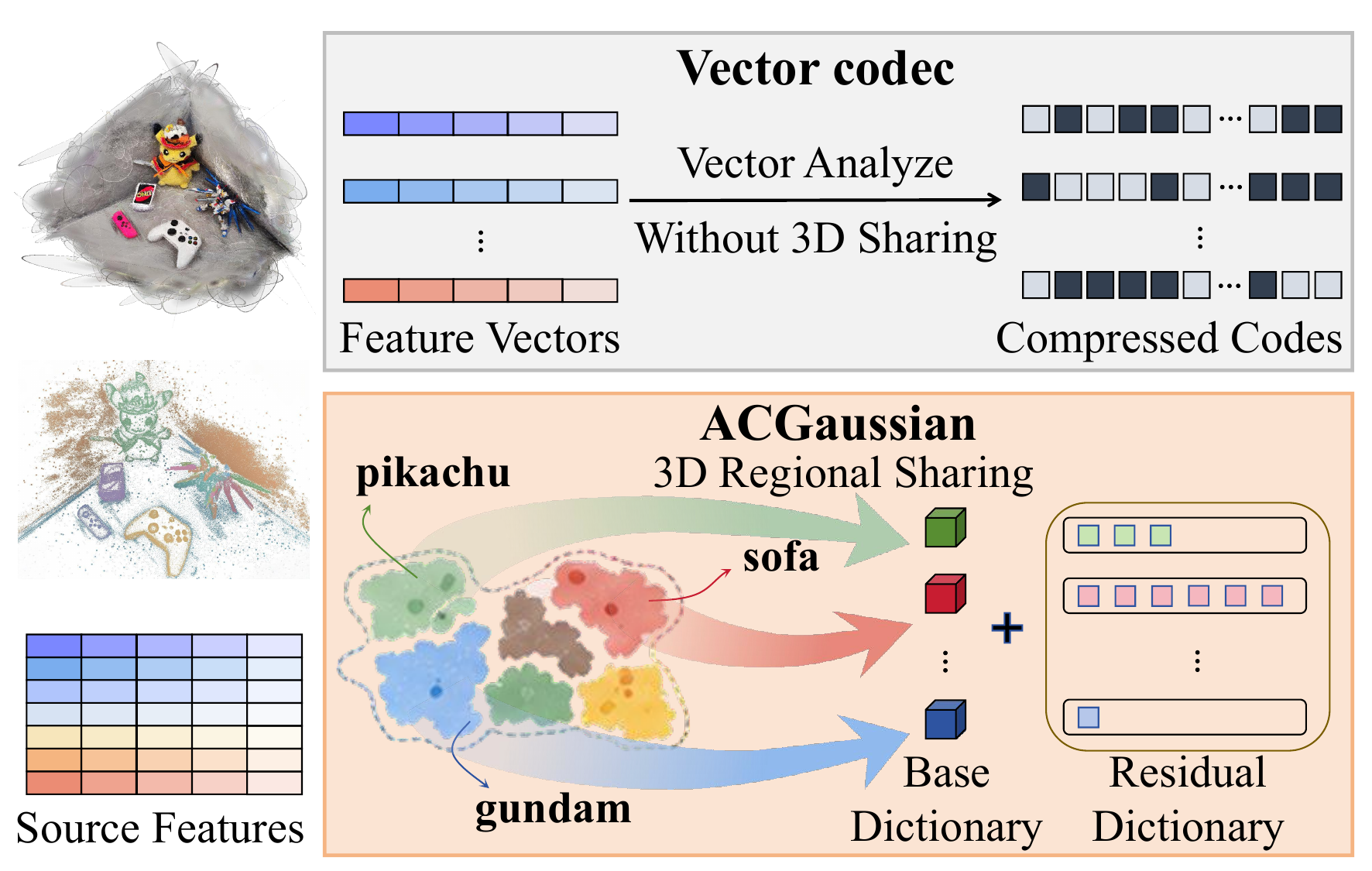}
\captionof{figure}{Conceptual comparison. Generic vector codecs ignore 3D structure (top). ACGaussian shares bases in 3D regions and codes local variation with residual codewords (bottom).}\label{fig:teaser}
\end{figure}

Existing compression routes address related but different objects. Geometry-oriented 3DGS codecs prune primitives or encode position, covariance, opacity, and appearance more efficiently~\cite{lee2024compact3dgs,fan2024lightgaussian,chen2026pcgs}. They remain complementary to the semantic payload that can still be larger than the full radiance field. Compact semantic systems, including LangSplat, CF$^3$, and DF-3DGS, redesign feature-field construction around low-dimensional or sparse carriers~\cite{qin2024langsplat,lee2025cf3,dai2025df3dgs}. Their compactness is tied to upstream training, and they do not provide a general post-hoc codec for an already trained semantic field.

In contrast, we address the post-hoc compression of an already trained semantic 3DGS field. Given fixed Gaussian geometry and a source feature matrix $X\in\mathbb{R}^{N\times D}$, ACGaussian encodes only $X$ and reconstructs one feature vector for each of the same $N$ Gaussian identifiers. Positions, covariances, opacities, colors, cameras, and the downstream rendering interface remain unchanged. This source-index-preserving setting isolates semantic compression from retraining a compact field, pruning primitives, or introducing a method-specific renderer.

In this paper, the central design of ACGaussian replaces independent row-wise coding with structure-guided regional sharing. As shown in Fig.~\ref{fig:teaser}, the principle is that neighboring Gaussians with coherent semantics share a common base code, while residual codewords capture local deviations from this shared representation. Specifically, we devise a regional sharing strategy that leverages training-view mask proposals and per-Gaussian alpha contributions to identify 3D shared regions suitable for feature sharing. The identified 3D regions is to delimit the spatial and semantic scope within which sharing occurs, and to provide candidate structures for subsequent adaptive partitioning. In parallel, an independent pointwise autoencoder is employed to map the source features to a low-dimensional latent space to eliminate dimensional redundancy in the high-dimensional semantic features. Thus, the subsequent base codewords and residual codewords can both be stored and optimized in a low-dimensional space. Moreover, we develop a semantic- and render-aware rate-distortion optimization that jointly constructs a structured dictionary comprising shared bases, assignment indices and residual codewords, thereby replacing the per-Gaussian storage of full semantic features. We refer to this dictionary as the semantic atlas, which constitutes the core representation of the final compressed bitstream, enabling one-shot recovery of the semantic features for all source Gaussians. 

Once trained, the resulting compact checkpoint contains the latent decoder, base and residual dictionaries, compressed assignment streams, and the metadata required for decoding. The semantic field is decoded once to recover the $N\times D$ semantic carrier at the original Gaussian identifiers, after which standard semantic 3DGS rendering proceeds without modification. In this way, ACGaussian reduces deployed semantic storage while leaving both the geometry and the renderer untouched. Importantly, it neither serializes the training-view side information nor relies on evaluation labels or test prompts during inference. 
The main contributions of this work are summarized as follows:

\begin{itemize}
    \item We formulate post-hoc semantic-field compression under a source-index-preserving constraint, enabling the same pipeline to compress diverse trained carriers without altering their Gaussian support or rendering interface.
    
    \item We introduce a proposal-guided 3D regional-sharing mechanism that combines training-view mask proposals, Gaussian alpha-compositing support, semantic compatibility, and 3D adjacency to construct a hierarchy of coherent candidate coding regions.
    
    \item We develop a semantic- and render-aware rate--distortion codec that operates in a compact latent space, adaptively selects the sharing granularity and residual capacity, and represents the field with shared bases, source-indexed assignments, and block-local residual codewords under explicit rate costs.
    
\end{itemize}

\begin{figure*}[t]
\centering
\includegraphics[width=0.99\linewidth]{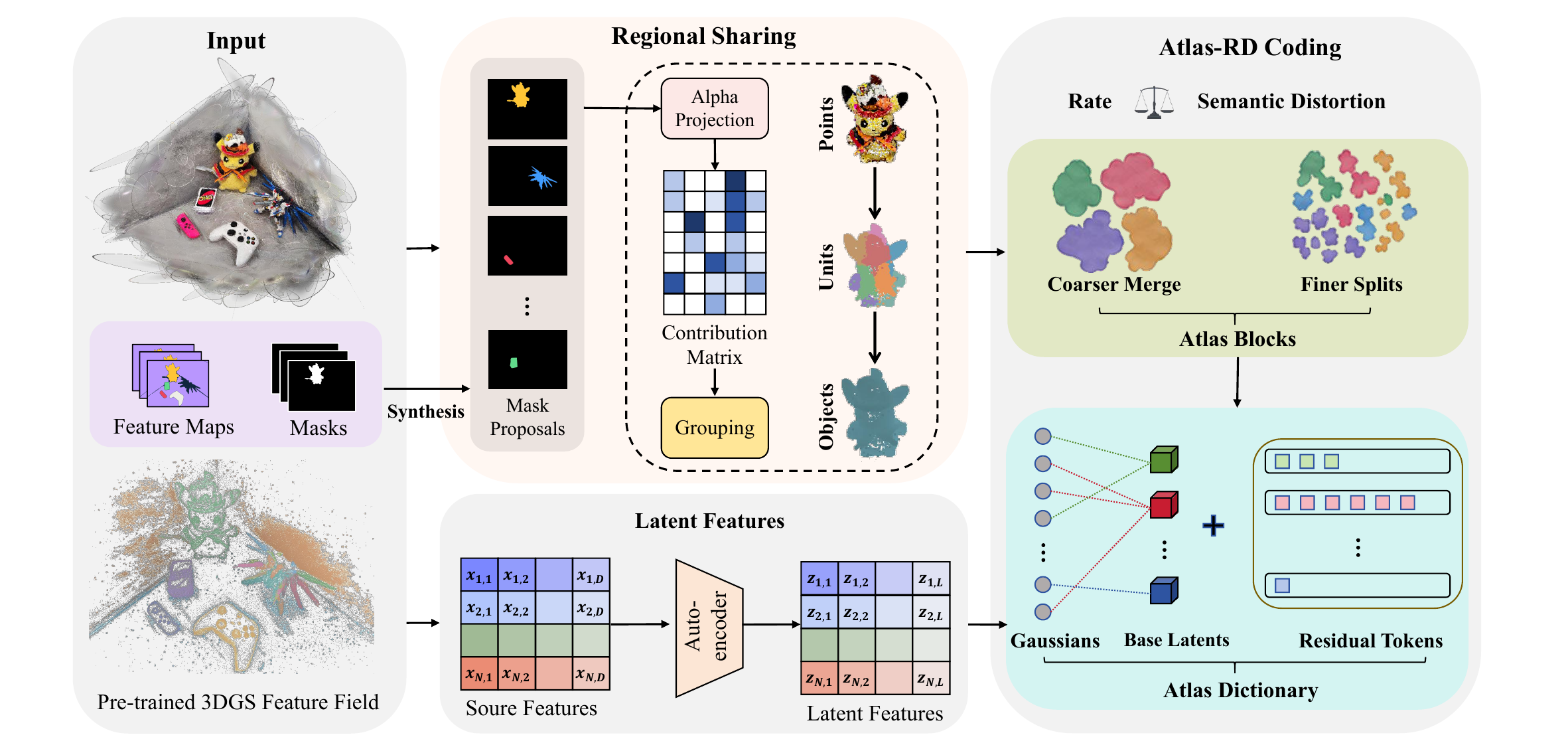}
\caption{Overview of ACGaussian. Image masks and features define candidate regions. Alpha contributions associate each region with source Gaussians, and cross-view grouping forms fine units and coarser sharing regions. In parallel, a pointwise autoencoder maps source features $X\in\mathbb{R}^{N\times D}$ to latents $Z\in\mathbb{R}^{N\times L}$. Rate--distortion optimization selects region granularity and residual capacity, producing shared bases, block-local residuals, and source-indexed assignments. 
}
\label{fig:pipeline}
\end{figure*}

\section{Related Work}
\textbf{\textit{Semantic Gaussian Fields.}}
OpenScene and OpenMask3D support open-vocabulary queries on 3D points or instances, while LERF embeds language features in a neural field~\cite{peng2023openscene,takmaz2023openmask3d,kerr2023lerf}. Feature-3DGS and LangSplat attach distilled features to Gaussian primitives and serve as two carriers in our experiments~\cite{zhou2024feature3dgs,qin2024langsplat}. Later Gaussian fields address holistic, promptable, or panoptic understanding~\cite{zuo2025fmgs,wu2024opengaussian,guo2026semanticgaussians,cen2025saga,zhai2025panogs}. Other systems group masks or Gaussians for segmentation and editing~\cite{ye2024gaussiangrouping,yan2024maskclustering}. These works construct or use semantic representations. Our groups instead serve as temporary coding regions for an already trained field, not stored or evaluated object predictions.

\textbf{\textit{Compression of Gaussian and Semantic Fields.}}
Most 3DGS compression methods target appearance attributes through pruning, quantization, or transforms~\cite{niedermayr2024compressed,lee2024compact3dgs,girish2024eagles,xie2024mesongs,fan2024lightgaussian}. Structured variants further use hash grids, self-organizing layouts, entropy models, or joint rate optimization~\cite{chen2024hac,morgenstern2024sog,chen2025fcgs,wang2024rdogaussian,ali2025elmgs,chen2026pcgs}. LightGaussian provides our compact geometry carrier, so RGB compression remains complementary to semantic compression. Another line reduces semantic storage during field construction. LangSplat and LEGaussians learn low-dimensional scene-specific carriers~\cite{qin2024langsplat,shi2024legaussians}, while DF-3DGS hierarchically compresses a semantic branch decoupled from appearance~\cite{dai2025df3dgs}. CF$^3$ trains an autoencoder, and sparsifies the field~\cite{lee2025cf3}. Unlike these approaches, ACGaussian operates after field construction and preserves the input tensor and Gaussian support.

\textbf{\textit{Feature-vector Compression.}}
Our same-source baselines cover complementary forms of vector compression. PCA projects features onto a linear subspace~\cite{jolliffe2002principal}; OPQ rotates them before product quantization~\cite{ge2013optimized}; QINCo2 uses learned conditional residual codebooks~\cite{vallaeys2025qinco2}; and TurboQuant combines rotation with scalar quantization~\cite{zandieh2026turboquant}. These methods receive exactly the feature tensor compressed by ACGaussian, but treat its rows as exchangeable vectors without Gaussian adjacency, proposal support, or semantic boundaries.

\section{Methodology}
\textbf{\textit{Problem Formulation.}} Consider a trained semantic 3D Gaussian field comprising $N$ fixed primitives,
$\mathcal G=\{(\mu_i,\Sigma_i,\alpha_i,c_i)\}_{i=1}^{N}$, where $\mu_i$, $\Sigma_i$, $\alpha_i$,
and $c_i$ denote the position, covariance, opacity, and appearance of the $i$-\textit{th} Gaussian, respectively. Each primitive is also associated with a
$D$-dimensional feature vector $x_i$, and all such features are collected into the matrix $X=[x_1,\ldots,x_N]^\top\in\mathbb{R}^{N\times D}$. We compress $X$ according to the following codec contract:
\begin{equation}
\mathcal B=\operatorname{Enc}(X;\mathcal G,\mathcal A),\qquad
\hat X=\operatorname{Dec}(\mathcal B;\mathcal G)\in\mathbb{R}^{N\times D},
\label{eq:codec_contract}
\end{equation}
where the fixed geometry $\mathcal G$ serves as shared side information used to restore assignment order. Row $i$ is assigned back to Gaussian $i$, thereby leaving the geometry, appearance, and the downstream renderer unchanged. The auxiliary observations $\mathcal A$ consists of the training camera poses, class-agnostic segmentation masks generated by an off-the-shelf foundation model such as SAM~\cite{kirillov2023sam}, and dense per-pixel semantic features extracted from the same imagery.

In particular, Fig.~\ref{fig:pipeline} provides a schematic overview of the proposed framework, wherein one branch identifies candidate 3D regions conducive to feature sharing, while the other independently eliminates channel-wise redundancy without reordering primitive indices. RD optimization selects the sharing granularity and local correction capacity:
\begin{equation}
\mathcal B^{\star}=\arg\min_{\mathcal B}
\mathcal D(X,\hat X;\mathcal G)+\lambda\widehat R(\mathcal B),
\label{eq:global_rd}
\end{equation}
where $\mathcal D$ measures semantic deviation  between the original and reconstructed feature representations; $\widehat R$ approximates the bitrate cost associated with the learned bases, residual codewords, and their corresponding assignments. The decoder remains fixed during partitioning, and all reported storage measurements are obtained directly from the serialized checkpoint rather than from any intermediate representation.

\subsection{Regional Sharing}
Image masks indicate semantic boundaries, but compression requires such cues to be mapped onto the fixed 3D Gaussians. For each training view, the class-agnostic masks are used to define candidate regions, termed as \emph{proposals}. Within each mask, we compute the average of the dense pixel features to capture its semantic content, and apply alpha compositing to quantify the extent to which each Gaussian contributes to the corresponding region. Specifically, for proposal $p$ in view $v$, the contribution of Gaussian $i$ is measured via alpha compositing as follows,
\begin{equation}
R_{ip}^{(v)}=s_p^{(v)}\sum_{u\in M_p^{(v)}}
T_i^{(v)}(u)\alpha_i^{(v)}(u),
\label{eq:proposal_contribution}
\end{equation}
where $M_p^{(v)}$ denotes the mask, $s_p^{(v)}$ represents its confidence, and
$T_i^{(v)}(u)\alpha_i^{(v)}(u)$ corresponds to the standard front-to-back alpha contribution at pixel $u$. Accordingly, $R_{ip}^{(v)}$ serves as the soft 3D support of the proposal.

Since a single view offers only partial and occasionally inconsistent evidence, we match proposals across different views only when both their descriptors and supported 3D regions are in agreement.  Subsequently, a connected set of such matched proposals forms a fine-grained sharing \emph{unit}. Each Gaussian is assigned to the unit for which it provides the strongest reliable support, or to the background if none exists. Furthermore, we flag a Gaussian's assignment as uncertain when it consistently falls near mask contours or receives comparable support from two units.

While conservative matching ensures the coherence of individual units, it may fragment a broader region into smaller, disconnected pieces. To address this, we construct a graph over the units, linking pairs that repeatedly appear adjacent in 3D space. The edge score between two units integrates semantic agreement, scale-relative proximity, and boundary confidence as follows:
\begin{equation}
S_{ab}=\cos(g_a,g_b)+\alpha_d\!\left[1-\frac{\bar d_{ab}}{\tau_r(r_a+r_b)}\right]_{+}
-\frac{\beta}{2}(\bar e_a+\bar e_b),
\label{eq:merge}
\end{equation}
where $g_a$, $r_a$, and $\bar e_a$ denote the descriptor, radius, and mean boundary uncertainty of unit $a$, respectively; $\bar d_{ab}$ represents the mean link distance to unit $b$. The bracket clips negative proximity values; $\alpha_d$, $\tau_r$, and $\beta$ control the proximity weight, spatial scale, and boundary penalty. An edge is retained only when both its semantic similarity and the combined score exceed their respective thresholds. Each connected component then provides a coarser sharing region,  denoted as \emph{object candidate}. Therefore, RD Coding receives both reliable fine-grained regions and broader sharing alternatives.

\subsection{Pointwise Latent Projection}
Although regional sharing removes redundancy among Gaussians, it leaves redundancy across feature channels unsolved. To mitigate this, we introduce a pointwise autoencoder, which projects source features into a low-dimensional latent space via  $z_i=E_\theta(x_i)\in\mathbb R^L$ and reconstructs them as $\tilde x_i=D_\phi(z_i)$. Its training objective is as follows:
\begin{equation}
\begin{aligned}
\mathcal L_{\mathrm{AE}}={}&
\frac{1}{\sum_i w_i}\sum_i w_i\!\left[
1-\cos(x_i,\tilde x_i)+\frac{\lambda_m}{D}\|x_i-\tilde x_i\|_2^2\right]\\
&+\frac{\lambda_z}{NL}\sum_i\|z_i\|_2^2,
\end{aligned}
\label{eq:ae_loss}
\end{equation}
where $w_i$ indicates the accumulated alpha visibility, $\lambda_m$ balances directional and magnitude fidelity, and $\lambda_z$ regularizes the latent scale. Row-wise processing preserves Gaussian identities. We retain source-ordered $Z$ and $D_\phi$, discard $E_\theta$, and use latent features as input to RD Coding.

\begin{figure*}[!t]
\centering
\includegraphics[width=0.99\linewidth]{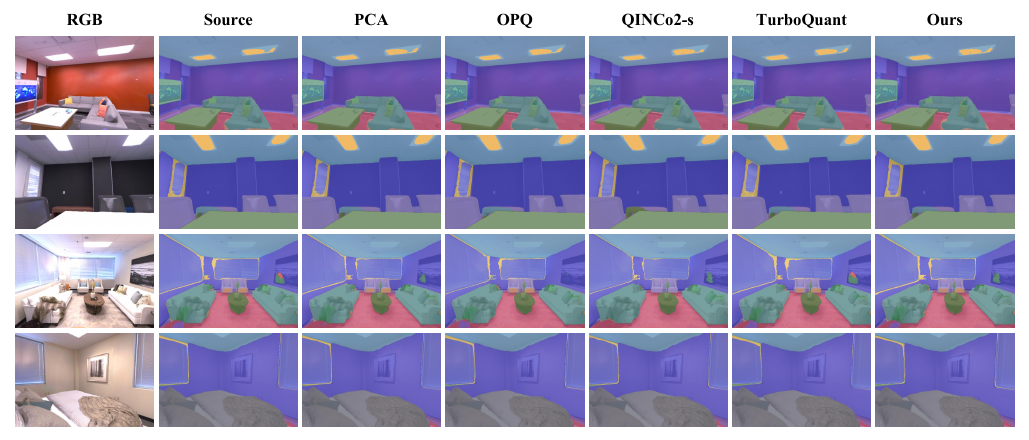}
\captionof{figure}{Semantic segmentation on the Replica dataset with LSeg features. All maps use the same classifier and palette.}
\label{fig:lseg_qual}
\end{figure*}

\begin{figure*}[!t]
\centering
\small
\setlength{\tabcolsep}{5pt}
\begin{tabular}{@{}ll@{\hspace{2pt}}rrrr@{\hspace{3pt}}rrrr@{\hspace{3pt}}rrrr@{}}
\toprule
 & & \multicolumn{4}{c}{Feature-3DGS} & \multicolumn{4}{c}{3DGS$^\ast$} & \multicolumn{4}{c}{LightG.$^\ast$} \\
\cmidrule(lr){3-6}\cmidrule(lr){7-10}\cmidrule(l){11-14}
 & & Storage$\downarrow$ & mIoU$\uparrow$ & Acc.$\uparrow$ & Time$\downarrow$ & Storage$\downarrow$ & mIoU$\uparrow$ & Acc.$\uparrow$ & Time$\downarrow$ & Storage$\downarrow$ & mIoU$\uparrow$ & Acc.$\uparrow$ & Time$\downarrow$ \\
\midrule
\multirow{6}{*}{\rotatebox[origin=c]{90}{LSeg}} & source & 840.3\,MB & 77.3 & 93.7 & -- & 332.7\,MB & 75.0 & 93.6 & -- & 144.8\,MB & 77.2 & 93.8 & -- \\
\cmidrule(l){2-14}
 & PCA & 6.6\,MB & 76.7 & 93.4 & \textbf{1.4\,s} & 5.2\,MB & 75.1 & 93.5 & \textbf{1.1\,s} & 2.3\,MB & 77.0 & \textbf{93.8} & \textbf{0.8\,s} \\
 & OPQ & 4.1\,MB & 76.5 & 93.5 & 3.8\,s & 3.4\,MB & 74.6 & 93.5 & 3.3\,s & 1.9\,MB & 77.1 & 93.7 & 2.0\,s \\
 & QINCo2-s & 20.1\,MB & 77.1 & \textbf{93.7} & 900.6\,s & 19.3\,MB & \textbf{75.3} & \textbf{93.6} & 2323.3\,s & 17.9\,MB & \textbf{77.3} & 93.6 & 1092.1\,s \\
 & TurboQuant & 105.6\,MB & \textbf{77.3} & \textbf{93.7} & 2.8\,s & 81.9\,MB & 75.2 & \textbf{93.6} & 1.5\,s & 36.5\,MB & \textbf{77.3} & 93.7 & \textbf{0.8\,s} \\
 & Ours & \textbf{0.7\,MB} & 74.5 & 92.9 & 288.7\,s & \textbf{0.5\,MB} & 74.8 & 93.4 & 453.9\,s & \textbf{0.4\,MB} & 76.3 & 93.6 & 370.6\,s \\
\midrule
\multirow{6}{*}{\rotatebox[origin=c]{90}{MaskCLIP}} & source & 843.9\,MB & 34.1 & 43.0 & -- & 332.7\,MB & 32.5 & 42.9 & -- & 144.8\,MB & 32.9 & 43.0 & -- \\
\cmidrule(l){2-14}
 & PCA & 6.7\,MB & 21.4 & 27.6 & \textbf{1.4\,s} & 5.2\,MB & 26.3 & 36.0 & \textbf{1.2\,s} & 2.3\,MB & 28.2 & 37.8 & \textbf{0.7\,s} \\
 & OPQ & 4.1\,MB & 30.8 & 38.8 & 3.5\,s & 3.4\,MB & 30.8 & 40.7 & 2.7\,s & 1.9\,MB & 31.2 & 41.0 & 1.2\,s \\
 & QINCo2-s & 20.1\,MB & 32.6 & 41.1 & 1452.3\,s & 19.3\,MB & 31.4 & 41.3 & 2186.7\,s & 17.9\,MB & 31.9 & 41.8 & 1595.1\,s \\
 & TurboQuant & 106.0\,MB & \textbf{34.0} & \textbf{42.8} & 2.2\,s & 81.9\,MB & \textbf{32.6} & \textbf{43.0} & 1.5\,s & 36.5\,MB & \textbf{32.9} & \textbf{42.9} & 0.9\,s \\
 & Ours & \textbf{0.7\,MB} & 29.2 & 37.9 & 268.7\,s & \textbf{0.5\,MB} & 30.1 & 40.1 & 445.3\,s & \textbf{0.4\,MB} & 30.8 & 40.4 & 341.9\,s \\
\bottomrule
\end{tabular}
\captionof{table}{Evaluation on the Replica dataset with LSeg and MaskCLIP. Time denotes offline encoding from prepared inputs; $^\ast$ marks fixed geometry augmented by alpha-weighted 2D-feature lifting.}
\label{tab:replica_codecs}
\end{figure*}

\subsection{Semantic- and Render-Aware RD Coding}
As shown in Fig.~\ref{fig:pipeline}, built upon the previously constructed regional hierarchy, the codec forms a coding partition by selecting spatially and semantically coherent regions across varying granularities. Each selected region is defined as a \emph{block}, which may contain a single object, merged objects, or a unit split from its object. One base latent is stored within each block.  After that, every \emph{residual layer} encodes the remaining reconstruction error with a compact, block-local codebook of correction vectors termed \emph{residual tokens}, where each Gaussian distribution selects no more than one token.
\begin{equation}
\hat z_i=m_{b_i}+\sum_{\ell=1}^{J}r_{\ell,b_i,t_i^\ell},
\qquad \hat x_i=D_\phi(\hat z_i),
\label{eq:atlas_decode}
\end{equation}
where $b_i$ denotes the block assigned to Gaussian $i$; $m_b$ represents its base; $r_{\ell,b,k}$ signifies token $k$ in layer $\ell$, and $t_i^\ell$ is its selector; a missing token is zero. This \emph{semantic atlas} reconstructs one latent row per source Gaussian.

Although finer blocks and residuals reduce  reconstruction error, they incur additional storage costs in terms of bases, tables, and indices. We define a rate proxy that estimates the costs. Given $B$ blocks, $J$ layers, a block size $n_b$, and $K_{b,\ell}$ local tokens, the estimated rate is:
\begin{equation}
\begin{aligned}
\widehat R={}&BL+\kappa N H(\mathbf b)\\
&+\sum_{\ell=1}^{J}\sum_{b=1}^{B}\!\left(K_{b,\ell}L+
\kappa n_b\log_2\!\max\{K_{b,\ell},1\}\right),
\end{aligned}
\label{eq:rate_proxy}
\end{equation}
where $\mathbf b=(b_1,\ldots,b_N)$ indicates the block-index stream and $H$ represents its entropy. The individual terms account for the storage of bases, losslessly coded block indices, and residual tables along with their selectors; $\kappa$ converts index bits into table-value units.

Solely considering rate reduction will lead to substantial semantic information loss. To address this, we introduce distortion as the core metric for quantifying semantic loss, and embed adaptive weights into the distortion calculation process to minimize such degradation. Specifically, we increase the relative importance of features that deviate from their corresponding regional prototypes, Gaussians with ambiguous boundary definitions, and Gaussians observed less strongly than other members of the same coarse region to achieve targeted protection for these critical elements. We denote the importance weight of Gaussian $i$ as $\rho_i$. Furthermore, we take the influence strength of Gaussian $i$ on the final rendered feature maps into full consideration. Since re-rendering every individual partition brings prohibitive computational overhead, we pre-cache the normalized alpha influence term $\bar v_i$ along with a fixed feature projection $\Pi$ for lower-dimensional directional comparison.  After performing normalization on the combined term $\rho_i(1+\eta\bar v_i)$, we obtain the final adjusted weight $\tilde\rho_i$. Finally, combining latent reconstruction error, decoded semantic discrepancy, and render-importance-weighted projected discrepancy, we formulate the distortion used in the RD decisions as follows,

\begin{equation}
\begin{aligned}
\mathcal D&=\sum_i\tilde\rho_i\!\left[
\|z_i-\hat z_i\|_2^2+\gamma L\,d_{\mathrm{sem}}(x_i,\hat x_i)\right.\\
&\left.\qquad+\eta L\bar v_i
d_{\cos}\!\left(\Pi x_i,\Pi D_\phi(m_{b_i})\right)\right],
\end{aligned}
\label{eq:semantic_dist}
\end{equation}
where $d_{\mathrm{sem}}$ is defined as cosine distance when the source features are \(L_2\)-normalized, and as squared Euclidean distance otherwise; $d_{\cos}=1-\cos$, and $\gamma$ balances latent and feature fidelity; $L$ aligns their scale. The last term evaluates the base alone because residuals are fitted after partitioning.

Afterwards, the partitioning procedure proceeds in a coarse to fine manner.  Initially, an adaptive upper bound $B_{\max}$, derived from the active units, constrains the total number of blocks while reserving capacity for refinement. When the number of objects exceeds the coarse-level allowance, a weighted $k$-means algorithm generates candidate mergers; these are accepted under the criterion of Eq.~\ref{eq:global_rd} only if the bitrate saved by the merge compensates for the resulting increase in  distortion. Afterwards, each object is reconsidered at unit granularity. Splits are retained only when their distortion reduction exceeds $\lambda$ times the estimated extra base, assignment, and residual-capacity cost. All candidate splits are ranked by their gain per unit rate; if a full split exceeds the remaining budget, the same test selects individual units.

Finally, each block base is defined as its weighted latent mean. In every residual layer, a weighted $k$-means clusters the remaining reconstruction error and assigns local tokens. Each candidate codebook table is kept only when its distortion reduction exceeds $\lambda$ multiplied by its token-and-selector rate. Then, a calibration step  is applied to refine the retained bases and tokens by  aligning them against pre-cached renderings and source-domain features, while the block assignments, codebook table sizes, and the parameter $D_\phi$ are kept fixed throughout this process.

\textbf{\textit{Bitstream and Deployment.}}
The final output of our model is the serialized checkpoint, including decoder, bases, residual tables, assignments, quantization data, offsets, and metadata. Proposals, units, objects, graphs, caches, $E_\theta$, and optimizer states are discarded. At the decoding stage, Eq.~\ref{eq:atlas_decode} restores $\hat X$ in source order for the unchanged renderer.

\begin{table}[!t]
\centering
\small
\begin{tabular}{@{}ll@{\hspace{7pt}}rrrr@{}}
\toprule
 & & Storage $\downarrow$ & mIoU $\uparrow$ & Acc. $\uparrow$ & Time $\downarrow$ \\
\midrule
\multirow{6}{*}{\rotatebox[origin=c]{90}{LangSplat}} & source & 16.2\,MB & 38.5 & 63.6 & -- \\
\cmidrule(l){2-6}
 & PCA & 5.4\,MB & 38.3 & \textbf{65.6} & \textbf{0.3\,s} \\
 & OPQ & 5.4\,MB & 38.4 & 63.6 & 1.0\,s \\
 & QINCo2-s & 15.5\,MB & \textbf{38.5} & 63.6 & 113.8\,s \\
 & TurboQuant & 6.0\,MB & 38.4 & 62.1 & 0.5\,s \\
 & Ours & \textbf{3.2\,MB} & 37.5 & 63.8 & 729.4\,s \\
\midrule
\multirow{7}{*}{\rotatebox[origin=c]{90}{3DGS$^\ast$}} & source & 1245.2\,MB & 54.2 & 83.2 & -- \\
\cmidrule(l){2-6}
 & PCA & 19.6\,MB & 22.1 & 44.3 & \textbf{2.9\,s} \\
 & OPQ & 10.6\,MB & 54.5 & 79.2 & 6.6\,s \\
 & QINCo2-s & 25.9\,MB & 53.7 & 82.3 & 1405.8\,s \\
 & TurboQuant & 288.0\,MB & 54.6 & \textbf{83.9} & 4.7\,s \\
 & CF$^3$ & 7.7\,MB & 51.1 & 75.8 & 3493.7\,s \\
 & Ours & \textbf{1.9\,MB} & \textbf{54.8} & 82.1 & 961.7\,s \\
\bottomrule
\end{tabular}
\caption{Evaluation on the LERF dataset with CLIP + SAM.}
\label{tab:lerf_codecs}
\end{table}

\begin{figure*}[!t]
\includegraphics[width=0.97\linewidth]{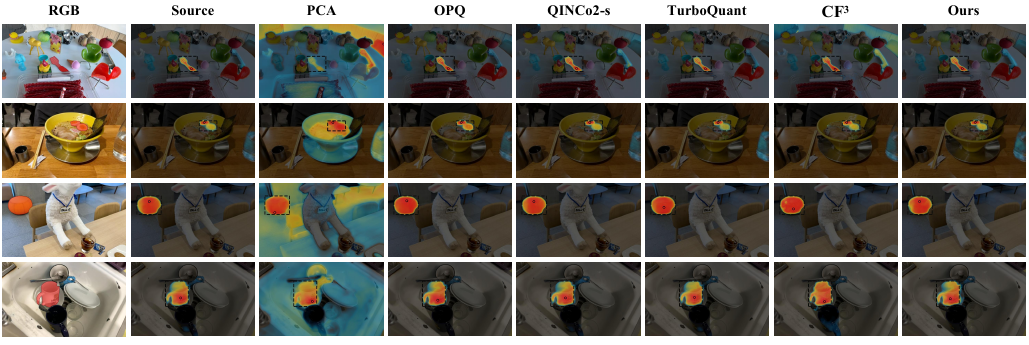}
\captionof{figure}{Qualitative comparison. We visualize open-vocabulary responses on LERF using CLIP with
SAM features. Rows query \emph{spatula}, \emph{egg}, \emph{yellow pouf}, and \emph{frog cup}. Color denotes cosine similarity to the text embedding. We overlay the ground truth segmentation for the query in red on the image for visualization.}
\label{fig:lerf_qual}
\end{figure*}

\section{Experiments}
To evaluate our method, we compare it against five representative vector and feature compression methods.

\textbf{\textit{Datasets and Evaluation settings.}}
Our evaluation uses four scenes from each of Replica~\cite{straub2019replica}, LERF~\cite{kerr2023lerf}, and 3D-OVS~\cite{liu2023weakly}. The four 3D-OVS scenes are \emph{office\_desk}, \emph{room}, \emph{snacks}, and \emph{sofa}. On Replica, we use either LSeg~\cite{li2022lseg} or MaskCLIP~\cite{zhou2022maskclip} as the semantic backbone and report mIoU and pixel accuracy. On LERF and 3D-OVS, we use CLIP with SAM and report mIoU and localization accuracy, where a prediction is correct when its peak response lies within the target region. All reported values are averages over the four scenes.

\textbf{\textit{Implementation Details.}}
During the training procedure, we adopt a single unified ACGaussian configuration: a mirrored $D$--256--128--64--16 autoencoder fitted for 2,500 iterations, with fine- and coarse-granularity  similarity thresholds set to 0.94 and 0.90 respectively, a rate-distortion trade-off parameter $\lambda=0.01$, a block-budget scaling factor of 3.6, and a maximum of 16 residual codewords per block. The render-aware RD operates with up to 32 views and 128 projected channels, followed by 100 calibration steps. Notably, no category-level annotations or evaluation queries are fed into the codec at any stage.

\begin{table}[!t]
\centering
\begin{tabular}{@{}l@{\hspace{8pt}}rrrr@{}}
\toprule
Codec & Storage $\downarrow$ & mIoU $\uparrow$ & Acc. $\uparrow$ & Time $\downarrow$ \\
\midrule
source & 625.9\,MB & 86.7 & 98.3 & -- \\
\midrule
PCA & 9.9\,MB & 86.8 & \textbf{100.0} & \textbf{1.5\,s} \\
OPQ & 5.7\,MB & 86.2 & 99.2 & 2.2\,s \\
QINCo2-s & 21.6\,MB & 87.0 & \textbf{100.0} & 792.6\,s \\
TurboQuant & 154.6\,MB & \textbf{87.1} & \textbf{100.0} & 2.8\,s \\
CF$^3$ & 3.1\,MB & 83.6 & 96.7 & 2623.9\,s \\
Ours & \textbf{0.8\,MB} & 86.2 & \textbf{100.0} & 779.8\,s \\
\bottomrule
\end{tabular}
\caption{Evaluation on 3D-OVS with CLIP + SAM. Vector codecs and Ours share one lifted 3DGS$^\ast$ field.}
\label{tab:ovs3d_codecs}
\end{table}

\subsection{Comparison with SOTAs}
We compare ACGaussian with two complementary categories of compression methods. PCA~\cite{jolliffe2002principal}, OPQ~\cite{ge2013optimized}, QINCo2-s~\cite{vallaeys2025qinco2}, and TurboQuant~\cite{zandieh2026turboquant} are generic vector compression methods that operate on the same source feature tensor as ours. PCA stores up to sixteen 8-bit coefficients, while OPQ uses eight 8-bit subquantizers, reduced to three for the three-dimensional LangSplat carrier. QINCo2-s uses eight 8-bit stages, 60 training epochs, and at most 100,000 training vectors, whereas TurboQuant applies rotation-assisted 4-bit scalar quantization. CF$^3$~\cite{lee2025cf3} represents the compact-field system: it lifts 2D features onto pretrained Gaussians, learns a low-dimensional representation with an autoencoder, and sparsifies the resulting feature field. Thus, CF$^3$ uses the same datasets, semantic backbones, and base RGB Gaussians in our evaluation, but constructs its own semantic carrier rather than compressing the same source tensor.

\textbf{\textit{Same-source Compression.}}
The comparison results are shown in Table~\ref{tab:replica_codecs}. From this table, we can observe that on the Replica with LSeg features lifted onto 3DGS$^\ast$, it reduces  the checkpoint from 332.7 to 0.5 MB (a compression of approximately $630\times$), while incurring only a $-0.2$ mIoU. By comparison,OPQ requires 3.4 MB to achieve 74.6 mIoU, and QINCo2-s requires 19.3 MB for 75.3 mIoU. Following LightGaussian, our method compresses 144.8 MB to 0.4 MB (roughly $325\times$), with a modest $-0.9$ mIoU degradation. On the Feature-3DGS benchmark, our method attains 0.7 MB at 74.5 mIoU, whereas QINCo2-s occupies 20.1 MB at 77.1 mIoU. 
Moreover, with MaskCLIP features lifted onto 3DGS$^\ast$, our method reduces 332.7 MB to 0.5 MB, while mIoU drops modestly from 32.5 to 30.1. On the LERF dataset, it compresses 1245.2 MB to 1.9 MB (a reduction of approximately $641\times$) and achieves 54.8 mIoU, compared with OPQ's 10.6 MB at 54.5 mIoU and QINCo2-s's 25.9 MB at 53.7 mIoU. On 3 D-OVS, our model reduces 625.9 MB to 0.8 MB (roughly $768\times$), with only a  $-0.5$ mIoU change. Across the four evaluations on lifted 3DGS$^\ast$, our proposed ACGaussian method  is $5.5$--$7.0\times$ more compact than OPQ and $13.3$--$39.5\times$ more compact than QINCo2-s, consistently trading modest semantic loss for substantially lower storage requirements. This further verifies that ACGaussian generalizes robustly across diverse datasets, feature backbones, and carrier architectures, consistently delivering extreme compression with only marginal semantic degradation.

\textbf{\textit{Comparison with Compact-field Systems.}}
The carrier is not fixed. On the LERF dataset, CF$^3$ requires 7.7 MB for 51.1 mIoU, whereas post-hoc ACGaussian attains higher 54.8 mIoU using only 1.9 MB. On the 3D-OVS dataset, CF$^3$ occupies 3.1 MB for 83.6 mIoU, versus 0.8 MB and 86.2 for ACGaussian. When compressing the already compact LangSplat carrier from 16.2 MB to 3.2 MB, ACGaussian gets a $-1.0$ mIoU drop, indicating that the relative gain diminishes once the upstream representation has already been heavily compressed. But this still demonstrates that ACGaussian provides complementary compression benefits beyond what is already achieved by the carrier's own compactness, while keeping semantic fidelity.

\textbf{\textit{Qualitative Results.}}
As depicted in Fig.~\ref{fig:lseg_qual}, on Replica, ACGaussian faithfully preserves the source field's principal regions and most object boundaries. On LERF, the method's responses remain well-localized around the queried concepts, with only minor discrepancies appearing near fine-grained boundaries shown in Fig.~\ref{fig:lerf_qual}. These findings indicate that our method is robust across diverse datasets and tasks, consistently maintaining high-quality semantic output even when storage is reduced by orders of magnitude.

\subsection{Ablation Study}
\begin{table}[!t]
\centering
\small
\begin{tabular}{@{}l@{\hspace{8pt}}rrrr@{}}
\toprule
Variant & Storage $\downarrow$ & mIoU $\uparrow$ & Acc. $\uparrow$ & Time $\downarrow$ \\
\midrule
\textit{w/o} units & 0.8\,MB & 73.8 & 93.2 & 287.0\,s \\
\textit{w/o} objects & 0.6\,MB & 74.3 & 93.2 & 284.3\,s \\
\textit{w} latent MSE & 0.5\,MB & 74.2 & \textbf{93.4} & \textbf{97.8\,s} \\
\textit{w/o} residuals & \textbf{0.4\,MB} & 68.3 & 91.1 & 272.0\,s \\
\midrule
\textbf{Ours} & 0.5\,MB & \textbf{74.8} & \textbf{93.4} & 453.9\,s \\
\bottomrule
\end{tabular}
\caption{Component ablation on the Replica dataset with LSeg. All variants compress the same lifted 3DGS$^\ast$ field.}
\label{tab:ablation}
\end{table}

In this section, we conduct a series of ablation studies to verify the effectiveness of each component in our framework. Table~\ref{tab:ablation} reports four ACGaussian variants evaluated on the lifted 3DGS$^\ast$ field with LSeg.

\textbf{\textit{Regional Organization.}}
The regional hierarchy is intended to identify where feature sharing is reliable before the RD stage decides how much sharing to retain. To test the role of its fine level, \textbf{\textit{w/o} units} bypasses the mask proposals and their cross-view association. It instead forms regions directly in 3D by connecting nearby Gaussians with similar source features. This alternative therefore retains spatial and feature similarity but removes the multi-view evidence that distinguishes coherent regions from accidental local similarity. Compared with the full model, storage increases from 0.5 to 0.8 MB and mIoU decreases from 74.8 to 73.8. The joint loss in compactness and quality indicates that proposal-derived units provide a more reliable scope for sharing than direct grouping in 3D alone.
The \textbf{\textit{w/o} objects} variant keeps these units but removes the graph-based aggregation that links compatible units into broader object candidates. Consequently, each unit is encoded independently rather than allowing RD optimization to begin from a coarser region and split it only where finer detail is worthwhile. This increases storage to 0.6 MB while reducing mIoU to 74.3. Although objects are not used as predicted instance labels, the result shows that they provide useful sharing contexts: combining related units avoids repeated bases, while the later RD split can still protect local differences.

\textbf{\textit{Semantic- and Render-Aware RD.}}
The \textbf{\textit{w} latent MSE} variant replaces the semantic- and render-aware distortion with plain latent-space reconstruction error and omits the subsequent render calibration. It therefore selects partitions and codebooks without considering the decoded feature direction or the influence of a Gaussian on rendered feature maps. At nearly unchanged storage, mIoU falls from 74.8 to 74.2, while encoding becomes $4.6\times$ faster. This indicates the combined quality benefit of task-aware RD decisions and calibration.

\textbf{\textit{Residual Coding.}}
The \textbf{\textit{w/o} residuals} retains the selected blocks but reconstructs every Gaussian using only its block's shared base. This verifies whether regional sharing alone can preserve the feature variation within a block. Removing the local correction tokens reduces storage from 0.5 to 0.4 MB, but mIoU drops by 6.5 points to 68.3 and accuracy by 2.3 points to 91.1. Thus, shared bases capture the dominant regional semantics, whereas residual tokens are important for recovering the within-region variation that would otherwise be lost through sharing. All these findings validate the intended division of labor within ACGaussian: units and objects determine where sharing is feasible, semantic- and render-aware RD determines which representation merits their allocated bitrate, and residuals restore the local information left out by the shared bases.

\section{Conclusion}
In this paper, we introduce ACGaussian, a post-hoc codec that compresses trained semantic Gaussian fields without changing primitive indices or the rendering interface. Specifically, we design a regional sharing strategy, which leverages training-view mask proposals and alpha contributions to identify 3D shared regions. Meanwhile, we utilize an independent pointwise autoencoder to project source features into a low-dimensional latent space. Furthermore, we develop a semantic- and render-aware rate-distortion optimization to construct a structured dictionary comprising shared bases, assignment indices and residual codewords for efficient compression. Extensive experimental evaluations demonstrate that ACGaussian achieves the smallest matched payloads at the evaluated point while maintaining competitive quality.

\section*{Acknowledgments}
This work was supported in part by the National Natural Science Foundation of China under Grants 62371310 and 62501403, in part by the Shenzhen Science and Technology Program (JCYJ20241202124415021), in part by the Guangdong Basic and Applied Basic Research Foundation under Grant 2026A1515010230, in part by the Scientific Foundation for Youth Scholars of Shenzhen University and Guangdong Provincial Key Laboratory of Visual Media and Multidimensional Intelligence (2026B1212010012).

\bibliography{references}

\end{document}